\pdfoutput=1
\documentclass[letterpaper]{article}
\usepackage{aaai2027}
\usepackage[hyphens]{url}  
\usepackage{graphicx} 
\usepackage{natbib}  
\usepackage{caption} 
\usepackage{algorithm}
\usepackage{algpseudocode}  

\usepackage{amsmath}
\usepackage{amssymb}
\usepackage{amsfonts}
\usepackage{amsthm}
\usepackage{bm}
\usepackage{mathtools}

\usepackage{booktabs}
\usepackage{multirow}
\usepackage{array}
\usepackage{makecell}

\usepackage{xspace}

\theoremstyle{definition}
\newtheorem{proposition}{Proposition}

\newtheorem{corollary}{Corollary}
\theoremstyle{remark}
\newcommand{\contriblist}{\par\noindent\hangindent=1em\hangafter=0\ignorespaces}
\newcommand{\contribitem}{\leavevmode\llap{\makebox[1em][l]{\textbullet}}\ignorespaces}
\newcommand{\modelname}{ADAPT-M\xspace}
\newcommand{\pdata}{p_{\mathrm{data}}}

\newcommand{\Norm}{\mathcal{N}}
\newcommand{\KL}{D_{\mathrm{KL}}}
\renewcommand{\Norm}[2]{\mathcal{N}\!\left(#1,\,#2\right)}
\renewcommand{\KL}[2]{D_{\mathrm{KL}}\!\left(#1\,\|\,#2\right)}
\newcommand{\Edist}[2]{\mathbb{E}_{#1}\!\left[#2\right]}
\newcommand{\Eq}[1]{Eq.~\eqref{#1}}

\title{ADAPT-M: Adaptive Observation-Conditioned\\ Priors for Multi-Task Robotic Manipulation}

\newcommand{\homepagelink}{\href{https://ru-arcl.github.io/ADAPT-M/}{\texttt{https://ru-arcl.github.io/ADAPT-M/}}}
\makeatletter
\newcommand{\authornotes}{\begingroup\long\def\@makefntext##1{\noindent\raggedright##1}%
  \footnotetext{Work done while Litao Liu (litao.liu@rutgers.edu), Sixu Lin, and Yunpeng Qing were interns at Shanghai AI Laboratory.\par\noindent Correspondence to Jingjin Yu (jingjin.yu@cs.rutgers.edu).}\endgroup}
\makeatother
\author{
    Litao Liu\textsuperscript{\rm 1,2},
    Qi Zhang\textsuperscript{\rm 2},
    Sixu Lin\textsuperscript{\rm 2,3},
    Yunpeng Qing\textsuperscript{\rm 2,4},
    Haoran Zhang\textsuperscript{\rm 2},\\
    Yifan Han\textsuperscript{\rm 1},
    Pengfei Yi\textsuperscript{\rm 1},
    Shaopeng Zhai\textsuperscript{\rm 2},
    Jingjin Yu\textsuperscript{\rm 1}
}
\affiliations{
    \textsuperscript{\rm 1}Department of Computer Science, Rutgers University--New Brunswick, NJ, USA\\
    \textsuperscript{\rm 2}Shanghai AI Laboratory, Shanghai, China\\
    \textsuperscript{\rm 3}The Chinese University of Hong Kong, Shenzhen, Guangdong, China\\
    \textsuperscript{\rm 4}Zhejiang University, Hangzhou, Zhejiang, China\\[1.1em]
    \homepagelink\\[0.6em]
}

\usepackage[hyperfootnotes=false]{hyperref}
\definecolor{linknavy}{RGB}{0,0,128}
\hypersetup{colorlinks=true, linkcolor=linknavy, citecolor=linknavy, urlcolor=linknavy}

\begin{document}

\maketitle
\authornotes

\begin{abstract}
Conditional variational autoencoder (CVAE) action heads enable single-pass continuous action generation, but have largely been replaced in recent vision--language--action (VLA) systems by diffusion, flow-matching, or discrete-token heads. ACT-style CVAE heads deploy a fixed, observation-independent latent prior, creating a train--inference mismatch. We propose ADAPT-M, a CVAE action head with an adaptive prior that predicts latent statistics from deployable observations. For a fixed posterior and decoder, the expected posterior--prior Kullback--Leibler (KL) divergence splits into an irreducible conditional-information term and a reducible prior-approximation term, and any adaptive prior family containing the fixed prior attains a KL no larger than it. Changing only the prior, ADAPT-M improves average supervised fine-tuning (SFT) success from 94.8\% to 97.5\% on LIBERO and from 58.3\% to 65.8\% on RoboTwin2.0 before any reinforcement learning. Residual refinement over the frozen adaptive-prior policy reaches 98.6\% and 79.5\% while cutting steps to success by 16.2\%, and transfers to a physical dual-arm platform without real-robot fine-tuning. Under a matched budget, the adaptive-prior head also outperforms diffusion, flow-matching, and normalizing-flow heads, positioning adaptive-prior CVAEs as competitive and extensible VLA action heads.
\end{abstract}

\begin{figure*}[t]
    \centering
    \includegraphics[width=1.0\textwidth]{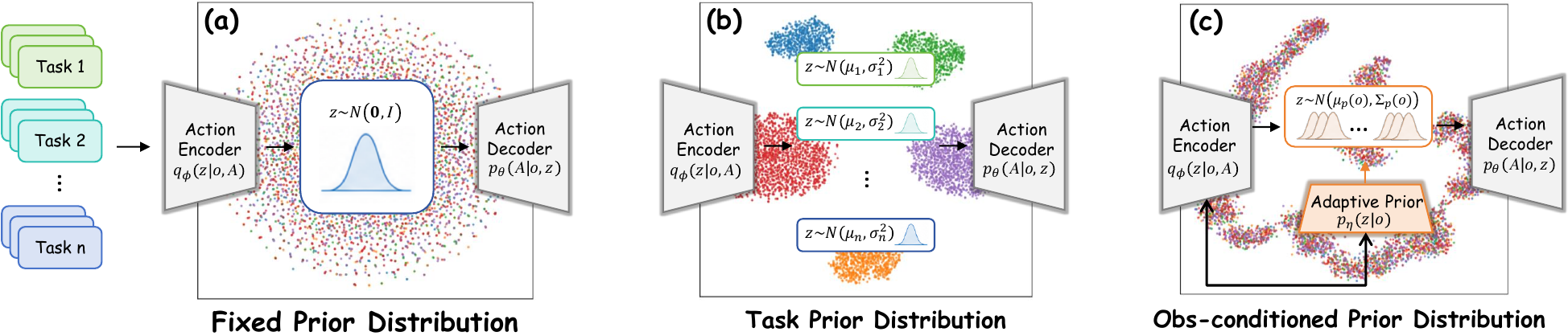}
\caption{\textbf{Latent posteriors under three CVAE prior choices.} Each panel t-SNE-embeds validation posterior means from the corresponding SFT run, colored by task for five RoboTwin2.0 tasks. The fixed isotropic prior (a) shows strong cross-task overlap, the task-indexed prior (b) separates tasks into tighter clusters, and the observation-conditioned prior of \modelname{} (c) is organized yet retains overlap. The panels are qualitative.}
    \label{fig:latent-regimes}
\end{figure*}

\section{Introduction}\label{sec:intro}

Vision--language--action (VLA) models commonly generate actions by iterative denoising, as in diffusion and flow-matching policies~\citep{liu2024rdt,team2024octo,black2024pi_0,intelligence2025pi05visionlanguageactionmodelopenworld,intelligence2025pi06vlalearnsexperience}, or by autoregressive decoding of quantized actions, as in OpenVLA and RT-2~\citep{kim2024openvla,brohan2023rt}. In contrast, the conditional variational autoencoder (CVAE) action head introduced by ACT~\citep{zhao2023act} provides single-pass continuous action generation, but has largely disappeared from recent VLA designs. We ask whether the latent prior of these heads limits their supervised performance in multi-task VLA policies.

CVAEs are well suited to robotic imitation because their latent variable can capture multimodal action-chunk distributions~\citep{sohn2015learning,hsiao2019learning}. However, ACT and MT-ACT~\citep{zhao2023act,bharadhwaj2024roboagent} replace the conditional prior of the CVAE with a fixed isotropic Gaussian and commonly decode from a reference latent at inference (Fig.~\ref{fig:latent-regimes}(a)). The decoder is therefore trained with an action-conditioned posterior latent but deployed with an observation-independent latent, creating a train--inference mismatch. 
A sufficiently flexible decoder, which also sees the observation, could absorb an observation-dependent shift and scale of this latent. Whether an explicit observation-conditioned prior helps a finite architecture under a fixed training budget is therefore an empirical question, which we answer with matched comparisons. The question is most pressing in multi-task manipulation, where tasks may require distinct behaviors while sharing locally compatible action segments. A per-task prior is an intermediate design whose latent statistics change across tasks but not with scene state or trajectory phase (Fig.~\ref{fig:latent-regimes}(b)).

We propose \modelname{}, a single-pass CVAE action head with an adaptive prior $p_\eta(z\mid o)$ that predicts latent statistics from information available at deployment. It allows the latent distribution to vary with the current observation, preserving task distinctions when action-relevant while retaining within-task trajectory variation (Fig.~\ref{fig:latent-regimes}(c)). For a fixed posterior and decoder, we show that the expected posterior--prior KL splits into an irreducible conditional-information term and a reducible prior-approximation term, and that any adaptive-prior family containing the fixed prior attains a KL no larger than it. Conditional latent priors are well established in robot learning (Sec.~\ref{sec:related_work}), and our contribution is their instantiation in an ACT-style VLA action head and its controlled evaluation.

We additionally study whether the resulting policy supports VLA post-training. After SFT, we freeze the vision--language model (VLM) and the complete CVAE action head and train an off-policy chunk-level residual policy to refine the predicted actions~\citep{ankile2025imitation,lin2026dygro}. Across LIBERO and RoboTwin2.0, the adaptive prior improves matched supervised closed-loop performance before any RL, while residual refinement improves the frozen policy and shortens successful trajectories. The resulting policies also transfer to a physical dual-arm platform without real-robot fine-tuning. Our primary contributions are:

\contriblist
\contribitem We study the fixed prior as a design choice of CVAE-based multi-task VLA policies and show in matched comparisons that replacing it improves supervised success.\\
\contribitem We propose ADAPT-M, an adaptive-prior CVAE head with single-pass continuous-action decoding, and show that the fixed prior is a restricted special case of our prior family, whose best attainable KL is no larger.\\
\contribitem We develop a frozen-base chunk-residual reinforcement fine-tuning (RFT) stage and show that adaptive-prior CVAEs are competitive imitation policies and RFT bases.
\par

\section{Related Work}
\label{sec:related_work}
\begin{figure*}[t]
    \centering
    \includegraphics[width=1.0\textwidth]{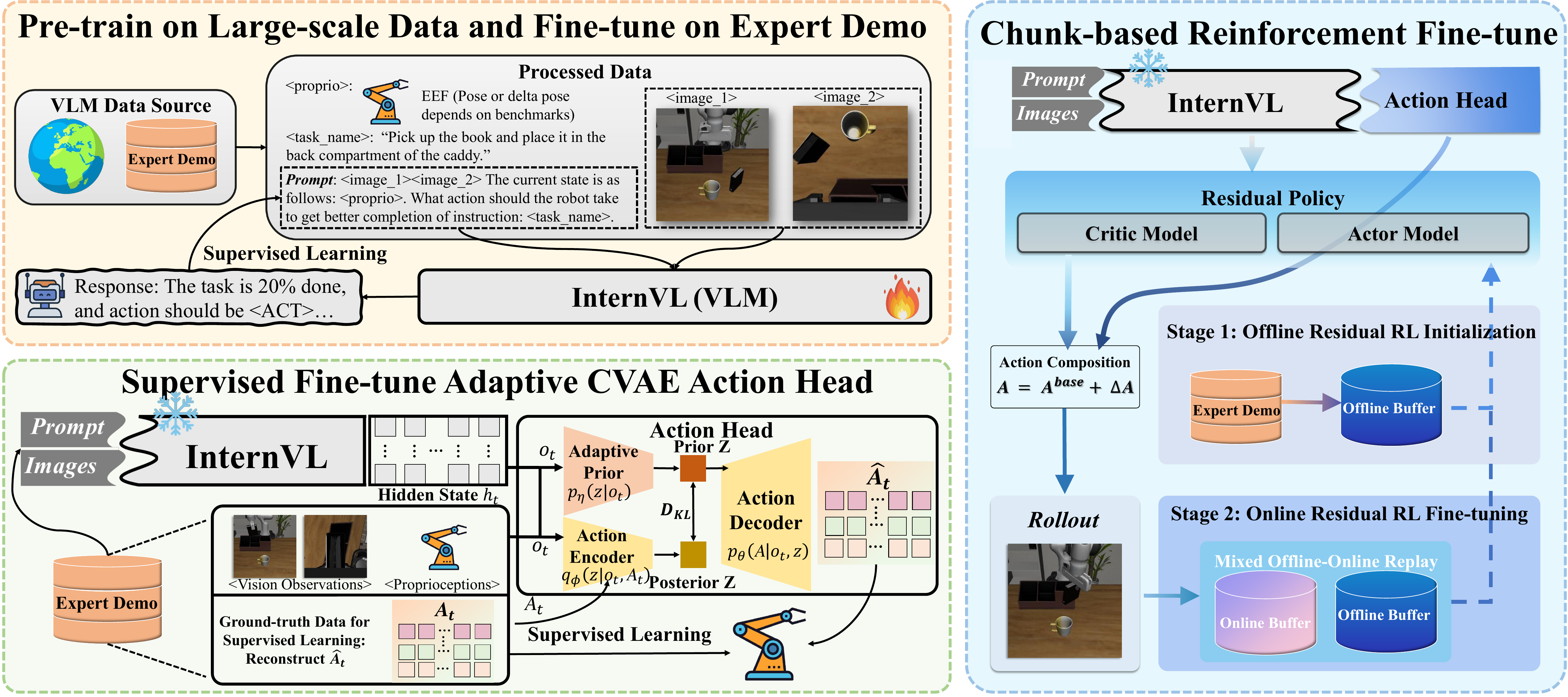}
\caption{\textbf{\modelname{} pipeline.} The VLM is pretrained, adapted, and frozen. SFT trains the adaptive-prior CVAE head, and RFT learns a bounded residual on its chunk. The prior and the decoder both take $o_t=(h_t,o_t^v,o_t^p)$, where $h_t$ is the VLM hidden state.}
    \label{fig:pipeline}
\end{figure*}

\noindent\textbf{Action Generation in VLA Policies.} Recent VLA policies primarily use discrete-token or continuous denoising action heads. Token-based methods quantize actions and decode them autoregressively~\citep{brohan2022rt,brohan2023rt,kim2024openvla,pertsch2025fast}, while diffusion and flow-matching policies generate continuous action chunks through iterative refinement~\citep{chi2023diffusion,liu2024rdt,team2024octo,intelligence2025pi06vlalearnsexperience}. CVAE heads instead provide single-pass continuous decoding through an explicit latent variable~\citep{zhao2023act}. Although the original CVAE uses a learned conditional prior~\citep{sohn2015learning}, ACT-style robotic implementations often adopt a fixed prior for deterministic inference~\citep{zhao2023act,bharadhwaj2024roboagent,liu2026foam}. We revisit this choice for modern VLA action heads.

\noindent\textbf{Multi-Task Learning and Conditional Priors.} Multi-task learning can improve generalization through shared representations, although task relationships may be cooperative or conflicting~\citep{crawshaw2020multi,chen2018gradnorm,yu2020gradient,standley2020tasks}. Robotic tasks often share low-level behaviors such as reaching and grasping while requiring distinct task-specific actions~\citep{bharadhwaj2024roboagent,brohan2022rt,jang2022bc}. Learned conditional priors are also well established in robot learning. Play-LMP and TACO-RL learn latent-plan priors conditioned on the current and goal observations~\citep{lynch2020learning,rosetebeas2023tacorl}, SPiRL learns a state-conditioned skill prior~\citep{pertsch2021spirl}, and PLATO predicts latent affordances from play~\citep{belkhale2023plato}. Unlike PEARL, which infers task context from history~\citep{rakelly2019pearl}, \modelname{} conditions a Gaussian prior on VLA observation features inside an ACT-style action-chunk decoder, aiming to keep both task distinctions and within-task variation.

\noindent\textbf{VLA Post-Training.} Action-head design also determines how readily a VLA policy can be post-trained. Token-based VLAs naturally support PPO- or GRPO-style optimization~\citep{schulman2017proximal,ouyang2022training,guo2025deepseek,lu2025vla,li2025simplevla,yu2025rlinf,chen2025tgrpo,tan2025interactive,zhu2025wmpo}, whereas diffusion and flow policies require specialized continuous-policy objectives~\citep{chen2025conrft}. To equip our adaptive-prior CVAE head with a practical post-training pathway, we build on chunk-level and residual reinforcement learning (RL)~\citep{li2025reinforcement,li2023residualq,ankile2025residual,liu2026foresight}. ReSkill similarly adds a residual to a frozen skill decoder and skill prior~\citep{rana2023reskill}. We freeze the complete supervised VLA policy and use off-policy chunk-level SAC to train a residual actor that corrects whole action chunks given observation features and the predicted base chunk. This design improves the policy without modifying the learned prior or decoder, extending the CVAE head from a supervised imitation policy to a base for refinement.

\section{Methodology}\label{sec:method}

\modelname{} is organized as a hierarchical VLA policy (Fig.~\ref{fig:pipeline}). We first adapt a pretrained VLM to robot demonstrations and extract a hidden state that summarizes the instruction and observation. With this representation frozen, we train an ACT-style CVAE action expert, replacing its fixed latent prior with the adaptive prior. The posterior, prior, and decoder are optimized jointly, while only the prior and decoder are needed to produce a continuous action chunk at test time. Finally, an optional residual refinement stage leaves the SFT policy unchanged and learns bounded corrections at the chunk level.

\subsection{Vision-Language Conditioning}
\label{sec:method:vlm}

We initialize the vision--language backbone from a pretrained InternVL2-8B~\citep{chen2024internvl}, continue pretraining it on large-scale robot and egocentric datasets, including Open X-Embodiment and Ego4D~\citep{o2023open,grauman2024ego4d}, and then fine-tune it on benchmark-specific expert demonstrations. Each example is formatted as a multi-turn sequence whose input $\mathbf{x}_t$ contains multi-view RGB observations, proprioception, and a natural-language instruction, as illustrated in the top-left of Fig.~\ref{fig:pipeline}. The target response $\mathbf{y}_t$ contains action-related supervision and a dedicated \texttt{<ACT>} token. Across these adaptation stages, the VLM is optimized with the autoregressive next-token prediction objective:
\begin{equation}
    \mathcal{L}_{\mathrm{VLM}}
    =
    -\sum_{i=1}^{|\mathbf{y}_t|}
    \log p_\psi
    \left(
        y_{t,i}
        \mid
        \mathbf{x}_t,\mathbf{y}_{t,<i}
    \right),
    \label{eq:vlm_loss}
\end{equation}
where $\psi$ denotes the VLM parameters. To connect the VLM with the continuous action expert, we use the final-layer hidden state of the \texttt{<ACT>} token:
\begin{equation}
    h_t
    =
    \mathrm{VLM}_{\psi}(\mathbf{x}_t)_{\texttt{<ACT>}} .
    \label{eq:act_token_hidden}
\end{equation}
The action expert is conditioned on $h_t$ together with visual features $o_t^v$ and proprioception $o_t^p$, and we define
$o_t=(h_t,o_t^v,o_t^p)$. After demonstration fine-tuning, the VLM is frozen and all subsequent optimization is restricted to the CVAE action head or residual policy. Consequently, all prior variants share the same VLM representation and differ only in how the latent supplied to the decoder is modeled.

\subsection{Observation-Conditioned CVAE Prior}
\label{sec:method:cvae}

Given the current observation $o_t$, the action expert predicts an
$H$-step action chunk
\begin{equation}
    A_t=(a_t,\ldots,a_{t+H-1})\in\mathbb{R}^{H d_a}.
    \label{eq:action_chunk}
\end{equation}
Dropping the time index, we model the action distribution as
\begin{equation}
    p_{\theta,\eta}(A\mid o)
    =
    \int p_\theta(A\mid o,z)\,p_\eta(z\mid o)\,dz,
    \label{eq:conditional_cvae}
\end{equation}
with decoder $p_\theta(A\mid o,z)$ and learned prior $p_\eta(z\mid o)=\Norm{\mu_p(o)}{\Sigma_p(o)}$. During training, a posterior $q_\phi(z\mid o,A)=\Norm{\mu_q(o,A)}{\Sigma_q(o,A)}$ also sees the demonstrated chunk $A$, which is not available at deployment. Both Gaussians have diagonal covariance. We draw the posterior latent by reparameterization,
\begin{equation}
z=\mu_q(o,A)+\sigma_q(o,A)\odot\epsilon,\qquad
\epsilon\sim\Norm{\bm 0}{I},
\label{eq:reparameterization}
\end{equation}
so reconstruction gradients reach the posterior and the decoder. The KL term below trains the prior to predict from $o$ alone the latent that the posterior infers from $o$ and $A$, which gives the latent structure in Fig.~\ref{fig:latent-regimes}(c).

We optimize the beta-weighted CVAE objective derived from the conditional evidence lower bound,
\begin{equation}
\begin{split}
\mathcal{L}_{\mathrm{CVAE}}(o,A)
={}&
\Edist{q_\phi(z\mid o,A)}
       {-\log p_\theta(A\mid o,z)}
\\
&+\beta\,
\KL{q_\phi(z\mid o,A)}{p_\eta(z\mid o)} .
\end{split}
\label{eq:elbo}
\end{equation}
The reconstruction term is an $L_1$ loss $\mathcal L_{\mathrm{rec}}$, the mean absolute error over the valid, unpadded coordinates of the normalized action chunk. For a factorized Laplace decoder with fixed scale $b$, the mean negative log-likelihood per valid coordinate is $\mathcal L_{\mathrm{rec}}/b+\log(2b)$, so this loss is the first term of \Eq{eq:elbo} up to scale and an additive constant. During training and in our validation $L_1$, $z$ is drawn from the posterior, which sees the target chunk; this measures reconstruction, not deployment prediction error. The weight $\beta$ trades fitting individual chunks against making their posterior latents predictable from $o$, and is shared by the fixed- and adaptive-prior variants.
At test time the policy samples one latent $z_t\sim p_\eta(z\mid o_t)$ whenever a new chunk is due and decodes
\begin{equation}
    A_t^{\mathrm{base}}=\mathrm{dec}_\theta(o_t,z_t).
    \label{eq:base_action}
\end{equation}
Each action chunk is generated in a single decoder pass.

\noindent\textbf{Fixed-prior baseline.} The matched baseline of Fig.~\ref{fig:latent-regimes}(a) uses the same posterior, decoder, data, and training schedule but restricts the deployment prior to $p_0(z)=\Norm{\bm 0}{I}$:
\begin{equation}
\begin{split}
\mathcal{L}_{\mathrm{fixed}}(o,A)
={}&
\Edist{q_\phi(z\mid o,A)}
       {-\log p_\theta(A\mid o,z)}
\\
&+\beta\,\KL{q_\phi(z\mid o,A)}{\Norm{\bm 0}{I}} .
\end{split}
\label{eq:fixed}
\end{equation}
This baseline remains a valid latent-variable policy whose only restriction is that the latent presented to the decoder cannot respond to $o$. Since the decoder also receives $o$, a sufficiently flexible decoder could absorb the map $\epsilon\mapsto\mu_p(o)+\sigma_p(o)\odot\epsilon$ and represent the same action distribution with the fixed prior $p_0$. The comparison thus tests a parameterization under a similar architecture and training budget.

\noindent\textbf{Per-task-prior diagnostic.} The additional diagnostic regime in Fig.~\ref{fig:latent-regimes}(b) replaces the constant reference with a learned diagonal Gaussian indexed by task identity $c$,
\begin{equation}
    p_\tau(z\mid c)
    =\Norm{\mu_c}{\mathrm{diag}(\sigma_c^2)} .
    \label{eq:task_prior}
\end{equation}
Its objective is \Eq{eq:elbo} with $p_\eta(z\mid o)$ replaced by $p_\tau(z\mid c)$, everything else unchanged, so the task label selects the same Gaussian at every step of that task. It therefore separates coarse task identity from the current scene and trajectory state, modeling between-task variation in latent statistics but not within-task changes. We treat this regime as a diagnostic, because whenever $o$ already carries the task identifier, $p_\tau$ is a restricted member of the same family as $p_\eta$.

\noindent\textbf{KL Decomposition and Prior-Family Guarantee.} With the posterior and decoder held fixed, we compare priors through the expected regularizer
\begin{equation}
\begin{gathered}
R(\pi)
=
\Edist{\pdata(o,A)}
{\KL{q_\phi(z\mid o,A)}{\pi(z\mid o)}},
\\[2pt]
\bar q_\phi(z\mid o)
=
\Edist{\pdata(A\mid o)}
{q_\phi(z\mid o,A)} .
\end{gathered}
\label{eq:Rdef}
\end{equation}
We abbreviate $\bar q_o=\bar q_\phi(\cdot\mid o)$ and
$\pi_o=\pi(\cdot\mid o)$. Let $\mathcal G$ denote the family of all
observation-conditioned Gaussian priors, and let
$\mathcal P_\Theta\subseteq\mathcal G$ denote the family realizable by
the prior network. For any prior family $\mathcal F$, define
\begin{equation}
R_{\mathcal F}
=
\inf_{\pi\in\mathcal F}R(\pi).
\label{eq:family_risk}
\end{equation}
The fixed prior $p_0(z)=\Norm{\bm 0}{I}$ has $R_{\mathrm{fix}}=R(p_0)$ and lies in $\mathcal P_\Theta$, since the prior network can output a constant.

\begin{proposition}[Aggregation and prior-family containment]
\label{prop:gain}
For any observation-conditioned prior $\pi(z\mid o)$,
\begin{equation}
\begin{aligned}
R(\pi)
={}&I_r(A;Z\mid O)\\
&+\Edist{\pdata(o)}{\KL{\bar q_o}{\pi_o}} ,
\end{aligned}
\label{eq:aggregation}
\end{equation}
where $r(o,A,z)=\pdata(o,A)q_\phi(z\mid o,A)$ is the joint law of observation, action chunk, and posterior latent, and $I_r(A;Z\mid O)$ is the conditional mutual information between the action chunk and the latent given the observation under $r$. If $\mathcal P_\Theta$ contains the constant map $\Norm{\bm 0}{I}$, then
\begin{equation}
R_{\mathcal G}\le R_{\mathcal P_\Theta}\le R_{\mathrm{fix}}.
\label{eq:family_order}
\end{equation}
\end{proposition}

\Eq{eq:aggregation} shows that the expected KL keeps an irreducible term whenever the posterior carries action information beyond $o$, so the adaptive prior can only reduce the remaining term by better matching the observation-dependent aggregated posterior. A finite shared network may not reach the best Gaussian prior, but it can always recover the fixed prior as a constant output. These results hold with the posterior and decoder fixed. \hyperref[app:cvae-derivation]{App.~A} gives the full proof.

\subsection{Residual Chunk-based Policy Refinement}
\label{sec:method:rft}

Residual RFT tests whether the SFT policy admits further improvement without being modified. The VLM and the SFT action expert stay frozen. At chunk decision $k$, with $t=kH$, the base policy predicts $A_k^{\mathrm{base}}$. A Gaussian residual actor fuses the frozen VLM hidden state, pooled visual features, proprioception, and the base chunk, and produces
\begin{equation}
\begin{split}
u_k&\sim\Norm{\mu_\omega(o_t,A_k^{\mathrm{base}})}
                  {\sigma_\omega^2(o_t,A_k^{\mathrm{base}})},\\
\Delta A_k&=s_\Delta\tanh(u_k),\qquad
A_k=A_k^{\mathrm{base}}+\Delta A_k ,
\end{split}
\label{eq:residual_action}
\end{equation}
where $s_\Delta$ bounds the correction. Given the sampled base chunk, the residual has the tractable conditional log-density
\begin{multline}
\log\pi_\omega^\Delta(\Delta A_k\mid o_t,A_k^{\mathrm{base}})
=\textstyle\sum_{i}\big[\log\mathcal N(u_{k,i};\mu_{\omega,i},\sigma_{\omega,i}^2)\\
{}-\log s_\Delta-\log\big(1-\tanh^2u_{k,i}\big)\big],
\label{eq:residual_density}
\end{multline}
with the sum over the $Hd_a$ chunk entries and $\mu_\omega,\sigma_\omega$ evaluated at $(o_t,A_k^{\mathrm{base}})$. The entropy we regularize is therefore the conditional residual entropy $\mathcal H(\Delta A_k\mid o_t,A_k^{\mathrm{base}})$, averaged over base samples. The composed chunk passes through the same de-normalization and environment interface as the SFT policy, so this stage alters neither the prior nor the decoder, and the critics evaluate it from the same observation features.
The primitive reward pairs sparse task completion with a per-step penalty,
\begin{equation}
r_t=r_{\mathrm{succ}}\mathbf{1}\{\text{success at }t\}
-\lambda_{\mathrm{step}}\mathbf{1}\{\text{not terminated}\},
\label{eq:reward}
\end{equation}
so among policies that succeed, the one that finishes sooner collects a larger return.
Executing the $H$ actions induces a chunk-level process with reward and terminal flag
\begin{equation}
R_k=\sum_{j=0}^{H-1}r_{kH+j},\quad d_k=\mathbf{1}\{\text{chunk }k\text{ terminates}\}.
\label{eq:chunk_reward}
\end{equation}
The transition advances from $o_t$ to $o_{t+H}$ unless the environment terminates inside the chunk. With inter-chunk discount $\Gamma=\gamma^{H}$, the residual maximizes
\begin{equation}
J(\pi_\omega^\Delta)=\Edist{\pi_\omega^\Delta}{\textstyle\sum_{k}\Gamma^{k}R_k}.
\label{eq:chunk_return}
\end{equation}
Because $R_k$ sums the rewards within a chunk without discounting, \Eq{eq:chunk_return} is a chunk-level objective, not the primitive-step discounted return. We optimize its maximum-entropy version, which adds $\alpha$ times the conditional residual entropy at every chunk decision. Twin critics are trained off-policy with the soft actor--critic (SAC)~\citep{haarnoja2018soft} target, in which the terminal flag $d_k$ keeps completed or truncated chunks from bootstrapping,
\begin{equation}
\begin{aligned}
y_k={}&R_k+(1-d_k)\Gamma\big[\\
&\min_{i\in\{1,2\}}\bar Q_{\bar\xi_i}(o_{t+H},A_{k+1})\\
&-\alpha\log\pi_\omega^\Delta(\Delta A_{k+1}\mid o_{t+H},A_{k+1}^{\mathrm{base}})
\big] ,
\end{aligned}
\label{eq:chunk_critic_target}
\end{equation}
where $A_{k+1}=A_{k+1}^{\mathrm{base}}+\Delta A_{k+1}$ is sampled from the current composed policy at $o_{t+H}$. The base chunk is decoded from a fresh sample $z\sim p_\eta(z\mid o_{t+H})$, and the residual is sampled from $\pi^\Delta_\omega$ as in \Eq{eq:residual_action}. The barred critics denote target networks. Early in training, the actor objective also includes a decaying behavior-cloning (BC) anchor $\lambda_{\mathrm{BC}}\lVert A_k-A_k^{\mathrm{beh}}\rVert_2^2$. 

The critics are warm-started with Cal-QL~\citep{nakamoto2023cal} on demonstration rollouts before online interaction. The rollout actors then collect chunk-level transitions, while the learner updates only the residual actor and critics using mixed replay. Operating at the chunk level reduces policy decisions by a factor of $H$ while aligning the refinement horizon with SFT. \hyperref[app:hparams]{App.~C} provides more implementation details and hyperparameters of the RFT loop.

\begin{algorithm}[t]
\caption{\modelname{} training loop.}
\label{alg:adaptm-training}
\small
\begin{algorithmic}[1]
\Require $\mathcal D_E$; frozen $\mathrm{VLM}_\psi$; $q_\phi,p_\eta,\mathrm{dec}_\theta$;
$\pi^{\Delta}_{\omega}$; critics $Q_{\xi_1},Q_{\xi_2}$; horizon $H$, scale $s_\Delta$, discount
$\Gamma=\gamma^{H}$, entropy weight $\alpha$, target rate $\tau$, step sizes $\lambda_{\mathrm{S}},\lambda_{Q},\lambda_{\pi}$;
budgets $T_{\mathrm{SFT}},N$; actor start $N_{\mathrm{off}}$.

\Statex \texttt{// Stage 1: CVAE action head finetuning}
\For{$T_{\mathrm{SFT}}$ steps}
    \State $(\mathbf x_t,A^E_t)\sim\mathcal D_E$,\;
    $o_t\gets(h_t,o^v_t,o^p_t)$ by \Eq{eq:act_token_hidden}
    \State $(\phi,\eta,\theta)\mathrel{-}=
    \lambda_{\mathrm{S}}\nabla\mathcal L_{\mathrm{CVAE}}(o_t,A^E_t)$
    \Comment{\Eq{eq:elbo}}
\EndFor
\State Freeze $(\psi,\phi,\eta,\theta)$;\; base policy $b_{\mathrm{SFT}}$ decodes by
\Eq{eq:base_action}

\Statex \texttt{// Stage 2: residual RL loop}
\State $\bar\xi_i\gets\xi_i$;\; fill $\mathcal B_{\mathrm{off}}$ from $\mathcal D_E$ by
\Eq{eq:chunk_reward};\; $\mathcal B_{\mathrm{on}}\gets\varnothing$
\For{$j=1,\ldots,N$}
    \State at $j\!=\!N_{\mathrm{off}}$, start actors running $b_{\mathrm{SFT}}$ with the residual
    of \Eq{eq:residual_action} into $\mathcal B_{\mathrm{on}}$
    \State $(o,A^{\mathrm{beh}},R,d,o^{+})\sim
    \mathcal B_{\mathrm{off}}\cup\mathcal B_{\mathrm{on}}$
    \State $A^{\mathrm{base}}\gets b_{\mathrm{SFT}}(o)$, $\Delta A\sim\pi^{\Delta}_{\omega}(\cdot\mid o,A^{\mathrm{base}})$, $A^{\pi}\gets A^{\mathrm{base}}+\Delta A$;\;
    same at $o^{+}$ with a fresh base sample, without gradient
    \State terminal-masked target $y$ by \Eq{eq:chunk_critic_target}
    \State $\mathcal L_{Q}\gets\sum_{i}
    \lVert Q_{\xi_i}(o,A^{\mathrm{beh}})-y\rVert_2^2$, plus the warm-start regularizer while $j<N_{\mathrm{off}}$
    \State $\mathcal L_{\pi}\gets\alpha\log\pi^{\Delta}_{\omega}(A^{\pi}-A^{\mathrm{base}}\mid o,A^{\mathrm{base}})
    -\min_i Q_{\xi_i}(o,A^{\pi})
    +\lambda_{\mathrm{BC}}(j)\lVert A^{\pi}-A^{\mathrm{beh}}\rVert_2^2$
    \State $\xi_i\mathrel{-}=\lambda_{Q}\nabla\mathcal L_{Q}$;\;
    $\omega\mathrel{-}=\lambda_{\pi}\nabla\mathcal L_{\pi}$;\;
    $\bar\xi_i\gets\tau\xi_i+(1-\tau)\bar\xi_i$
\EndFor
\end{algorithmic}
\end{algorithm}

\subsection{Training Pipeline and Implementation}
\label{sec:training-implementation}

Alg.~\ref{alg:adaptm-training} summarizes the two-stage training loop of \modelname{}. In Stage~1, we freeze the fine-tuned VLM and optimize the posterior $q_\phi$, adaptive prior $p_\eta$, and decoder $\mathrm{dec}_\theta$ using the $\beta$-CVAE objective in \Eq{eq:elbo}. After SFT, the complete base policy is frozen. Stage~2 trains only the residual actor $\pi^\Delta_\omega$ and critics $Q_{\xi_1},Q_{\xi_2}$. Training begins with chunk transitions constructed from expert demonstrations and then switches to mixed offline--online replay after $N_{\mathrm{off}}$ updates, while asynchronous actors collect transitions using the bounded residual correction in \Eq{eq:residual_action}. RFT refines the predicted action chunks without modifying the base policy. \hyperref[app:hparams]{App.~C} lists the hyperparameters of both stages.

\section{Experiments}\label{sec:experiment}

Our experiments address five questions. (1) How much does the adaptive prior improve matched supervised performance over the fixed prior? (2) How does the adaptive-prior CVAE-based VLA compare with existing VLA policies, which serve as contextual references? (3) How do CVAE heads compare with diffusion, flow-matching, and normalizing-flow heads in a controlled setting, and what does the prior add to the cost at inference? (4) How much does residual RFT improve the frozen adaptive-prior policy? (5) How well does ADAPT-M transfer to real-world robotic manipulation?

\begin{figure*}[t]
    \centering
    \includegraphics[width=\textwidth]{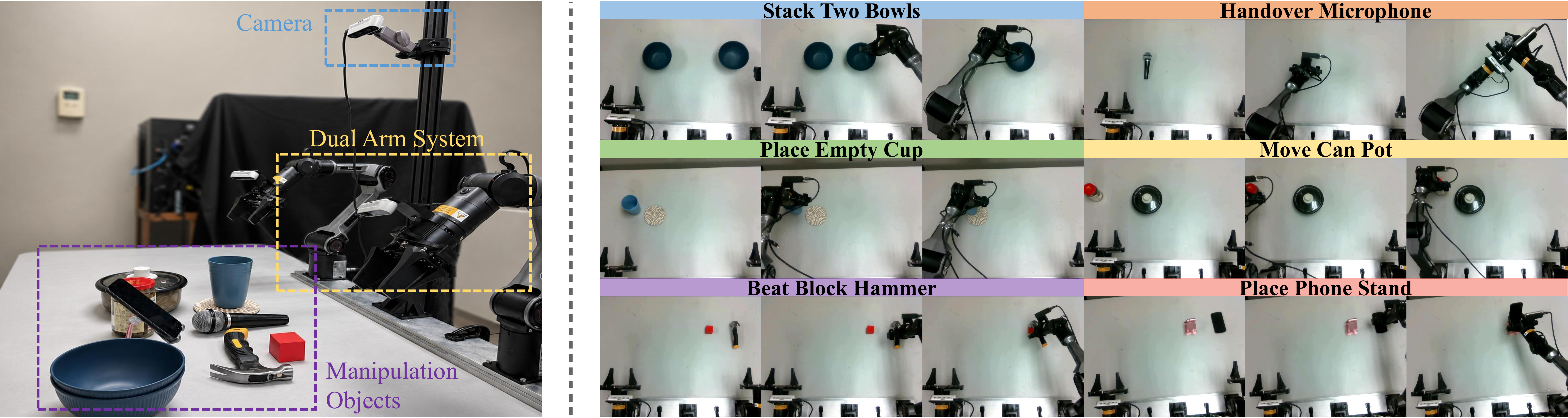}
\caption{\textbf{Real-robot setup.} Left: the dual-arm platform. Right: rollout snapshots for the six transferred tasks.}
    \label{fig:sim2real}
\end{figure*}

\subsection{Experimental Setup}
\label{sec:exp}

\noindent\textbf{Dataset and Benchmarks.} LIBERO~\citep{liu2023libero} contains four suites (Spatial, Object, Goal, and Long) with 10 tasks each. We train on the official demonstrations after filtering failed demonstrations~\citep{kim2025fine} and evaluate 500 per suite. RoboTwin2.0~\citep{chen2025robotwin} provides contact-rich bimanual tasks under domain randomization. We use six tasks with 1{,}000 randomized demonstrations each and evaluate 100 held-out seeds per task. They are Beat Block Hammer (BBH), Handover Mic (HMic), Stack Two Bowls (STB), Place Empty Cup (PEC), Place Phone Stand (PPS), and Move Can Pot (MCP). The held-out simulator configurations vary object poses, appearances, and camera conditions. RoboTwin2.0 also models a real bimanual tabletop workspace closely enough that a policy trained in its simulator can be deployed on the corresponding hardware without further training. We follow the sim-to-real protocol of SimpleVLA-RL~\citep{li2025simplevla} and evaluate the same six tasks on a physical platform (Fig.~\ref{fig:sim2real}, left), which pairs two AgileX PiPER arms with three RealSense D435 cameras, matching the simulated tabletop layout. 

\noindent\textbf{Baselines and Implementation.} We compare ADAPT-M with representative SFT and RFT methods on LIBERO and RoboTwin2.0, as listed in Tabs.~\ref{tab:libero}, \ref{tab:robotwin2-sim}, and \ref{tab:libero-rft}. On LIBERO, the supervised baselines include Diffusion Policy~\citep{chi2023diffusion}, MT-ACT~\citep{bharadhwaj2024roboagent}, Octo~\citep{team2024octo}, OpenVLA~\citep{kim2024openvla}, SpatialVLA~\citep{qu2025spatialvla}, $\pi_0$-FAST~\citep{pertsch2025fast}, KI-VLA~\citep{driess2025knowledge}, OpenVLA-OFT~\citep{kim2025fine}, and $\pi_{0.5}$~\citep{intelligence2025pi05visionlanguageactionmodelopenworld}. The RFT baselines include VLA-RL~\citep{lu2025vla}, TGRPO~\citep{chen2025tgrpo}, SimpleVLA-RL~\citep{li2025simplevla}, RIPT-VLA~\citep{tan2025interactive}, and RLinf~\citep{yu2025rlinf}. On RoboTwin2.0, the supervised baselines include $\pi_0$~\citep{black2024pi_0}, RDT~\citep{liu2024rdt}, and OpenVLA-OFT~\citep{kim2025fine}. We additionally compare with OpenVLA-OFT fine-tuned using SimpleVLA-RL~\citep{li2025simplevla}. 
Baseline results come from their papers or from previously published work such as \citet{lin2026dygro}, with their own backbones, training data, and evaluation protocols, so they serve only as reference points. 
Our controlled comparison is a matched pair of fixed-prior and adaptive-prior CVAEs, with all other components and training settings held constant. Unless stated otherwise, our pipeline pairs a pretrained InternVL2-8B~\citep{chen2024internvl} with a CVAE action head trained according to Alg.~\ref{alg:adaptm-training}. 
All experiments run on eight NVIDIA A800 80 GB GPUs.

\subsection{Experiment Analysis}
\label{sec:exp:matched}

\begin{table}[t]
    \centering
    \small
    \begin{tabular*}{\columnwidth}{@{\extracolsep{\fill}}l@{\hspace{4.8pt}}c@{\hspace{4.8pt}}c@{\hspace{4.8pt}}c@{\hspace{4.8pt}}c@{\hspace{4.8pt}}c@{}}
        \toprule
        Method & Spatial & Object & Goal & Long & Avg. \\
        \midrule
        Diffusion Policy (from scratch) & 59.6 & 73.8 & 51.6 & 41.0 & 56.5 \\
        MT-ACT (from scratch) & 50.2 & 72.0 & 60.2 & 50.2 & 58.2 \\
        Octo & 78.7 & 85.5 & 84.2 & 51.0 & 74.9 \\
        OpenVLA & 82.1 & 87.3 & 77.4 & 51.8 & 74.7 \\
        SpatialVLA & 88.2 & 89.9 & 78.6 & 55.5 & 78.1 \\
        $\pi_0$-FAST & 96.4 & 96.8 & 88.6 & 60.2 & 85.5 \\
        KI-VLA & 96.6 & 97.2 & 94.6 & 84.8 & 93.3 \\
        OpenVLA-OFT & 97.7 & 98.0 & 96.1 & \textbf{95.3} & 96.8 \\
        $\pi_{0.5}$ & \textbf{98.8} & 98.2 & \textbf{98.0} & 92.4 & 96.9 \\
        \midrule
        \modelname{}~(fixed prior) & 95.4 & 96.2 & 95.8 & 91.8 & 94.8 \\
        \modelname{} (adaptive prior) & 97.6 & \textbf{99.8} &
        \textbf{98.0} & 94.6 & \textbf{97.5} \\
        \midrule
        $\Delta_{\rm prior}$ & +2.2 & +3.6 & +2.2 & +2.8 & +2.7 \\
        \bottomrule
    \end{tabular*}
\caption{\textbf{LIBERO SFT success (\%).} The two CVAE rows are matched, so $\Delta_{\rm prior}$ isolates the prior.}
    \label{tab:libero}
\end{table}

\noindent\textbf{LIBERO Supervised Evaluation.} Tab.~\ref{tab:libero} places \modelname{} against published LIBERO policies. Replacing the fixed prior raises the matched average from 94.8\% to 97.5\%, with point estimates increasing by 2.2 on Spatial, 3.6 on Object, 2.2 on Goal, and 2.8 on Long. 
The consistent suite-level ordering matters more than the small differences among those gains, because Object and Goal are already near saturation. 
Against published work the adaptive model takes the highest average in the table and the highest Object entry, and it ties the highest Goal entry, while $\pi_{0.5}$ retains Spatial and OpenVLA-OFT retains Long. Those public rows use their own backbones and training recipes, so boldface marks the numerical column maximum rather than a controlled ranking. Taken together, a single-pass continuous decoder remains competitive with iterative refinement and autoregressive token decoding at this scale, and the learned prior supplies a further 2.7 points over the same expert without it. Each entry comes from one training run evaluated on 500 episodes. At these success levels, the 95\% Wilson interval of a single suite spans about 1 to 5 points, and the 97.6\% interval on Spatial spans from 95.9\% to 98.6\%. The per-suite gains are therefore point estimates, and the evidence is their consistent sign across all four suites.

\begin{table}[t]
    \centering
    \small
    \begin{tabular*}{\columnwidth}{@{\extracolsep{\fill}}l@{\hspace{2pt}}c@{\hspace{2pt}}c@{\hspace{2pt}}c@{\hspace{2pt}}c@{\hspace{2pt}}c@{\hspace{2pt}}c@{\hspace{2pt}}c@{}}
        \toprule
        Method & BBH & HMic & STB & PEC & PPS & MCP & Avg. \\
        \midrule
        $\pi_0$ & 59 & 96 & 53 & 60 & 22 & 41 & 55.2 \\
        RDT & 22 & 95 & 42 & 42 & 18 & 33 & 42.0 \\
        OpenVLA-OFT (SFT) & 28 & 45 & 41 & 77 & 17 & 28 & 39.3 \\
        OpenVLA-OFT (RFT) & 72 & 89 & 76 & \textbf{94} & 40 & 61 & 72.0 \\
        \midrule
        \modelname{}~(fixed prior) & 54 & 94 & 76 & 42 & 40 & 44 & 58.3 \\
        \modelname{}~(fixed, RFT) & 68 & 98 & 84 & 68 & \textbf{65} & 62 & 74.2 \\
        \modelname{} (SFT) & 59 & 98 & 84 & 54 & 44 & 56 & 65.8 \\
        \modelname{} (RFT) & \textbf{75} & \textbf{99} & \textbf{93} & 77 &
        63 & \textbf{70} & \textbf{79.5} \\
        \midrule
        $\Delta_{\rm prior}$ & +5 & +4 & +8 & +12 & +4 & +12 & +7.5 \\
        $\Delta_{\rm RFT}$ & +16 & +1 & +9 & +23 & +19 & +14 & +13.7 \\
        \bottomrule
    \end{tabular*}
\caption{\textbf{RoboTwin2.0 success (\%), 100 seeds per task.} $\Delta_{\rm prior}$ is the SFT gain of the adaptive prior, and $\Delta_{\rm RFT}$ the gain of RFT on top of it.}
    \label{tab:robotwin2-sim}
\end{table}

\noindent\textbf{RoboTwin2.0 simulation results.} RoboTwin2.0 provides a more challenging bimanual, contact-rich setting with greater failure headroom than LIBERO. As shown in Tab.~\ref{tab:robotwin2-sim}, replacing the fixed prior improves average success from 58.3\% to 65.8\%, with gains on all six tasks and the largest improvements of 12 points on PEC and MCP. This 7.5-point gain is obtained before any RL and is larger than the 2.7-point improvement on LIBERO, consistent with the greater failure headroom, although two benchmark-level gains do not by themselves explain why their magnitudes differ.
RFT further raises average success to 79.5\%, exceeding the strongest baseline at 72.0\%. The largest gains occur on weaker SFT tasks, including 23 points on PEC and 19 points on PPS, while HMic improves by only one point from a 98\% base. All six tasks improve under both changes, with each result aggregated over 100 held-out seeds. The two increments answer different questions: $\Delta_{\rm prior}$ measures the supervised effect of the prior, whereas $\Delta_{\rm RFT}$ shows that the frozen adaptive-prior policy can be refined further; it does not show that the adaptive prior makes refinement more effective.

\begin{figure}[t]
\centering
\begin{minipage}[c]{0.40\columnwidth}\centering
  \includegraphics[width=\linewidth]{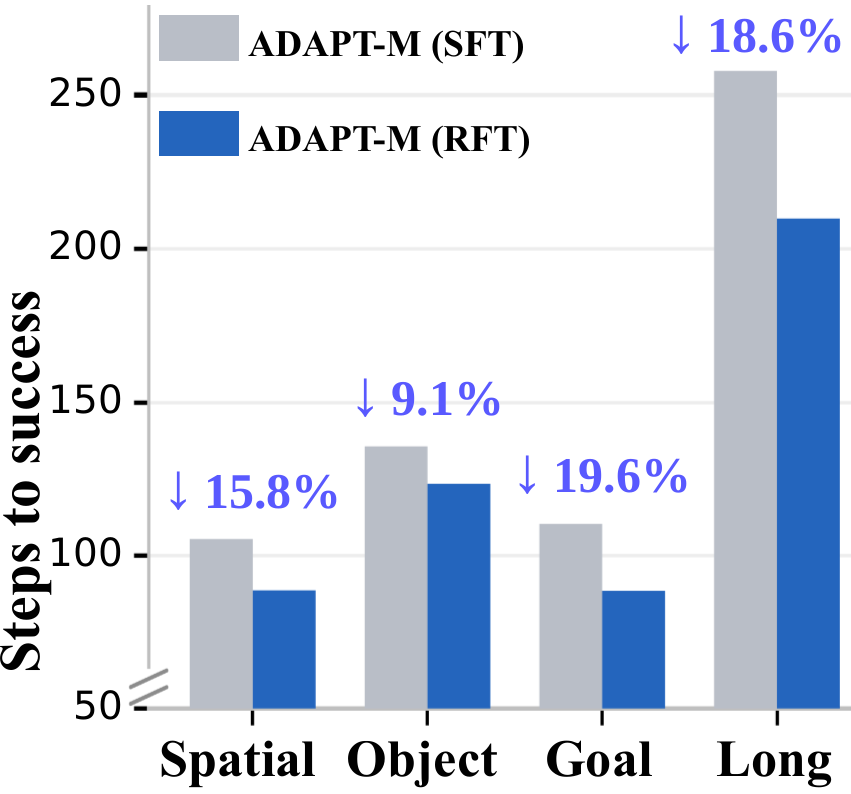}
\end{minipage}\hfill
\begin{minipage}[c]{0.58\columnwidth}\centering
  \small
  \setlength{\tabcolsep}{3pt}
  \begin{tabular}{@{}lccc@{}}
  \toprule
  Action head & Val. & SR & Lat. \\
  & $L_1\downarrow$ & (\%)$\uparrow$ & (ms) \\
  \midrule
  Diffusion & 0.530 & 47.0 & 78.9 \\
  Flow matching & 0.481 & 54.0 & 57.9 \\
  Normalizing flow & 0.524 & 49.4 & 51.6 \\
  Per-task prior & 0.150 & 78.6 & 55.9 \\
  Fixed prior $p_0$ & 0.126 & 82.4 & 54.8 \\
  Adaptive prior & \textbf{0.118} & \textbf{86.8} & 55.8 \\
  \bottomrule
  \end{tabular}
\end{minipage}

\begin{minipage}[t]{0.40\columnwidth}
  \captionof{figure}{\textbf{RFT efficiency.} Mean steps to first success over successful rollouts.}
  \label{fig:rft-efficiency}
\end{minipage}\hfill
\begin{minipage}[t]{0.58\columnwidth}
  \captionof{table}{\textbf{Action-head ablation on LIBERO-Spatial.} SR is closed-loop success rate and Lat.\ is median full-policy latency.}
  \label{tab:action-heads}
\end{minipage}
\end{figure}

\noindent\textbf{Action-head ablation.} Because the InternVL2-8B pipeline approaches saturation on LIBERO, we repeat the comparison on LIBERO-Spatial using a smaller frozen Qwen3-VL-2B backbone~\citep{bai2025qwen3vl} and a shared 40k-step budget. Every head reads the same frozen representation and keeps the same trunk width, depth, and chunk horizon, so the heads differ only in how they generate the chunk. This setting provides more headroom and better isolates the action head. As shown in Tab.~\ref{tab:action-heads}, the adaptive prior achieves the best CVAE validation $L_1$ and success rate, reaching 0.118 and 86.8\%, compared with 0.126 and 82.4\% for the fixed prior and 0.150 and 78.6\% for the per-task prior. 
The per-task-prior result indicates that task identity alone is insufficient, and that the prior benefits from adapting to the current observation and trajectory state.
The alternative continuous heads, diffusion~\citep{chi2023diffusion}, flow matching~\citep{lipman2022flow}, and normalizing flow~\citep{lind2025normalizing}, achieve 47.0--54.0\% success. All three CVAE heads reach higher success than these alternatives, and \hyperref[app:a2a]{App.~B} reports per-task results.

\begin{table}[t]
    \centering
    \small
\begin{tabular*}{\columnwidth}{@{\extracolsep{\fill}}l@{\hspace{5.2pt}}c@{\hspace{5.2pt}}c@{\hspace{5.2pt}}c@{\hspace{5.2pt}}c@{\hspace{5.2pt}}c@{}}
        \toprule
        Method & Spatial & Object & Goal & Long & Avg. \\
        \midrule
        VLA-RL & 90.2 & 91.8 & 82.2 & 59.8 & 81.0 \\
        TGRPO & 90.4 & 92.2 & 81.0 & 59.2 & 80.7 \\
        OFT + SimpleVLA-RL & 98.2 & 98.7 & \textbf{98.8} & 91.7 & 96.9 \\
        OFT + RIPT-VLA & 99.0 & 98.6 & 98.2 & 94.4 & 97.6 \\
        OFT + RLinf & \textbf{99.4} & 99.8 & \textbf{98.8} & 94.0 & 98.0 \\
        \modelname{} (RFT) & 99.2 & \textbf{100.0} & \textbf{98.8} & \textbf{96.4} & \textbf{98.6} \\
        \midrule
        $\Delta_{\rm RFT}$ & +1.6 & +0.2 & +0.8 & +1.8 & +1.1 \\
        \bottomrule
    \end{tabular*}
\caption{\textbf{LIBERO RFT success (\%).} $\Delta_{\rm RFT}$ is the gain over the SFT base in Tab.~\ref{tab:libero}, with 500 episodes per suite.}
    \label{tab:libero-rft}
\end{table}

\noindent\textbf{Execution efficiency improvement through RFT.} Tab.~\ref{tab:libero-rft} shows that \modelname{} reaches 98.6\% average success after residual fine-tuning, above the 98.0\% of OFT with RLinf and the 97.6\% of OFT with RIPT-VLA. Although the gain over the SFT base is only 1.1 points, within the evaluation uncertainty of a single 500-episode suite at this level of saturation, the effect of RFT is visible in execution length, because the per-step penalty in \Eq{eq:reward} also rewards shorter successful rollouts. Averaged over each policy's own successful episodes, the mean steps to first success shorten on all forty LIBERO tasks, by 6.0\% to 22.1\% individually and 16.2\% pooled. In Fig.~\ref{fig:rft-efficiency}, Goal improves most at 19.6\% and Object least at 9.1\%, and Object is also the suite whose SFT success is already highest at 99.8\%. 

\begin{table}[t]
    \centering
    \small
    \begin{tabular*}{\columnwidth}{@{\extracolsep{\fill}}l@{\hspace{3pt}}c@{\hspace{3pt}}c@{\hspace{3pt}}c@{\hspace{3pt}}c@{\hspace{3pt}}c@{\hspace{3pt}}c@{\hspace{3pt}}c@{}}
        \toprule
        Method & BBH & HMic & STB & PEC & PPS & MCP & Avg. \\
        \midrule
        OpenVLA-OFT (SFT) & 2/10 & 4/10 & 4/10 & 6/10 & 0/10 & 2/10 & 30.0 \\
        OpenVLA-OFT (RFT) & \textbf{5/10} & 7/10 & 6/10 & \textbf{7/10} & 2/10 & 5/10 & 53.3 \\
        \midrule
        \modelname{}~(fixed prior) & 3/10 & 5/10 & 5/10 & 3/10 & 2/10 & 3/10 & 35.0 \\
        \modelname{} (SFT) & 3/10 & 7/10 & 6/10 & 4/10 & 2/10 & 4/10 & 43.3 \\
        \modelname{} (RFT) & \textbf{5/10} & \textbf{9/10} & \textbf{8/10} & 6/10 & \textbf{3/10} & \textbf{6/10} & \textbf{61.7} \\
        \bottomrule
    \end{tabular*}
\caption{\textbf{Real-robot success over 10 trials per task.} Policies are transferred from RoboTwin2.0 without real-robot fine-tuning, and Avg.\ reports aggregate success over 60 trials.}
    \label{tab:sim2real}
\end{table}

\noindent\textbf{Sim-to-real transfer.} We deploy the RoboTwin2.0 policies on the physical platform without real-robot fine-tuning under randomized camera heights and object placements, as in the right panel of Fig.~\ref{fig:sim2real}. As shown in Tab.~\ref{tab:sim2real}, success improves from 21/60 for the fixed-prior variant to 26/60 for \modelname{} SFT and 37/60 after residual fine-tuning. The adaptive prior improves or matches all six tasks, while residual refinement improves every task. 
The residual actor never sees the physical robot, so the 11 additional successes it adds there, an 18.3-point gain, indicate that a correction learned in simulation survives the transfer. The refined policy reaches 61.7\% against 53.3\% for OpenVLA-OFT fine-tuned with SimpleVLA-RL. 
With ten trials per task, sixty in total, these are point estimates. The 95\% Wilson intervals of the fixed- and adaptive-prior SFT policies, [24.2, 47.6] and [31.6, 55.9], overlap. The refined policy reaches 79.5\% in simulation, so transfer costs it 17.8 points.

\noindent\textbf{Inference cost.} In Tab.~\ref{tab:action-heads}, the adaptive prior adds 0.61M parameters and raises the median full-policy latency over the fixed prior from 54.8 to 55.8\,ms, a small cost next to its success gains on LIBERO, RoboTwin2.0, and the real robot. Latency is the median of 400 calls with batch size 1, including image preprocessing and Qwen and DINOv2~\citep{oquab2023dinov2} feature extraction but not camera capture or robot execution. \hyperref[app:a2a]{App.~B} gives the full timing protocol.

\section{Conclusion and Future Work}
\label{sec:conclusion}

We revisit CVAE action heads for multi-task VLA policies and propose \modelname{}, which replaces the fixed prior with an adaptive prior while retaining single-pass continuous action decoding. With the posterior and decoder fixed, the expected posterior--prior KL splits into an irreducible conditional-information term and a reducible prior-approximation term, and an adaptive prior family containing the fixed prior attains a KL no larger than it. Empirically, the adaptive prior improves matched supervised success on LIBERO and RoboTwin2.0 before any RL, and the trend persists under real-robot transfer. A frozen-base chunk-level residual RFT stage further refines the policy, raising RoboTwin2.0 success to 79.5\% and shortening successful LIBERO rollouts by 16.2\%. These results show that adaptive-prior CVAEs remain competitive and extensible action heads for modern VLA policies, and that the choice of prior is a useful design parameter for CVAE action heads.

Nevertheless, this work has limitations. It does not test out-of-distribution generalization. On RoboTwin2.0, RFT improves both the fixed-prior and the adaptive-prior base, so it establishes compatibility with refinement, not a prior-specific advantage. The real-robot study uses only ten trials per task. Its policies are also transferred from simulation without real-world RL. The hardware results therefore show the trend of the simulation findings, not a direct measure of the real-world effect. Future work will enlarge the real-robot study, test robustness to unseen objects, layouts, and instructions, explore the prior latent as an RL optimization interface, and extend refinement to real-robot, human-in-the-loop learning.

\section*{Acknowledgments}
We thank the anonymous reviewers for their insightful suggestions. This work is supported in part by NSF awards IIS-2132972 and CCF-2309866, an Amazon Research Award, and an NVIDIA Academic Award.

\bibliography{references}

\appendix
\setcounter{table}{0}\renewcommand{\thetable}{A\arabic{table}}
\setcounter{figure}{0}\renewcommand{\thefigure}{A\arabic{figure}}
\setcounter{equation}{0}\renewcommand{\theequation}{A\arabic{equation}}
\setcounter{proposition}{0}\renewcommand{\theproposition}{A\arabic{proposition}}
\setcounter{corollary}{0}\renewcommand{\thecorollary}{A\arabic{corollary}}
\setcounter{lemma}{0}\renewcommand{\thelemma}{A\arabic{lemma}}
\renewcommand{\theHtable}{A\arabic{table}}\renewcommand{\theHfigure}{A\arabic{figure}}
\renewcommand{\theHequation}{A\arabic{equation}}\def\theHproposition{A\arabic{proposition}}
\def\theHcorollary{A\arabic{corollary}}\def\theHlemma{A\arabic{lemma}}

\section{Theory for the Observation-Conditioned Prior}
\label{app:cvae-derivation}

\subsection{Setup}

This appendix is self-contained. It restates the objects it uses, states every result, and proves each one. Proposition~\ref{prop:aggregation} and Proposition~\ref{prop:containment} together are Proposition~1 of the main text.

Let $A=(a_t,\ldots,a_{t+H-1})$ be a demonstrated action chunk and let $o$ be the information available to the action head. The model consists of a posterior $q_\phi(z\mid o,A)$, an adaptive prior $p_\eta(z\mid o)$, and a decoder $p_\theta(A\mid o,z)$, trained on the objective \[
\begin{aligned}
\mathcal{L}_{\mathrm{CVAE}}(o,A)
={}&\Edist{q_\phi(z\mid o,A)}{-\log p_\theta(A\mid o,z)}\\
&+\beta\,\KL{q_\phi(z\mid o,A)}{p_\eta(z\mid o)} ,
\end{aligned}
\] which is \hyperref[eq:elbo]{Eq.~(6)} of the main text. The fixed-prior baseline of \hyperref[eq:fixed]{Eq.~(8)} of the main text replaces $p_\eta(z\mid o)$ by the constant $p_0(z)=\Norm{\bm 0}{I}$ and leaves everything else unchanged.

The whole analysis concerns the second term. Holding the posterior and the decoder fixed, the expected regularizer attained by a candidate prior $\pi$ is \[ R(\pi)=\Edist{\pdata(o,A)}{\KL{q_\phi(z\mid o,A)}{\pi(z\mid o)}} , \] which is \hyperref[eq:Rdef]{Eq.~(10)} of the main text. Write \[ r(o,A,z)=\pdata(o,A)q_\phi(z\mid o,A) \] for the joint distribution induced by the data and the posterior, and define the aggregated posterior
\begin{equation}
\bar q_\phi(z\mid o)
=\Edist{\pdata(A\mid o)}{q_\phi(z\mid o,A)} ,
\label{eq:aggpost}
\end{equation}
abbreviated $\bar q_o=\bar q_\phi(\cdot\mid o)$, with $\pi_o=\pi(\cdot\mid o)$. Three families of priors appear below. $\mathcal G$ is all observation-measurable Gaussian conditionals, $\mathcal P_\Theta\subseteq\mathcal G$ is the subset a finite shared prior network can realize, and $\{p_0\}$ is the single fixed prior. Their best attainable regularizers are $R_{\mathcal G}=\min_{\pi\in\mathcal G}R(\pi)$, $R_{\mathcal P_\Theta}=\min_{\pi\in\mathcal P_\Theta}R(\pi)$ and $R_{\mathrm{fix}}=R(p_0)$.

Fixing the posterior and the decoder is what makes these comparisons well posed. It also limits them, since they characterize the KL term rather than the non-convex outcome obtained after all networks are retrained.

\subsection{Aggregation Decomposition}

\begin{proposition}[Aggregation decomposition]
\label{prop:aggregation}
For any observation-conditioned prior $\pi(z\mid o)$,
\begin{equation*}
\begin{aligned}
R(\pi)
={}&I_r(A;Z\mid O)\\
&+\Edist{\pdata(o)}{\KL{\bar q_o}{\pi_o}} .
\end{aligned}
\end{equation*}
Hence the optimum over all measurable conditional distributions is $\pi^\star(z\mid o)=\bar q_\phi(z\mid o)$, with
\begin{equation}
R(\pi^\star)=I_r(A;Z\mid O).
\label{eq:irreducible_kl}
\end{equation}
\end{proposition}

\begin{proof}
Insert $\bar q_\phi(z\mid o)$ inside the logarithm:
\begin{align}
R(\pi)
&=\Edist{r(o,A,z)}
{\log\frac{q_\phi(z\mid o,A)}{\bar q_\phi(z\mid o)}
+\log\frac{\bar q_\phi(z\mid o)}{\pi(z\mid o)}} \nonumber\\
&=I_r(A;Z\mid O) \nonumber\\
&\quad+\Edist{\pdata(o)}{\KL{\bar q_o}{\pi_o}} .
\end{align}
The second term is nonnegative and is zero exactly when $\pi(\cdot\mid o)=\bar q_\phi(\cdot\mid o)$ almost everywhere. The first term remains positive whenever the posterior contains action-specific information after conditioning on $o$.
\end{proof}

The identity is \hyperref[eq:aggregation]{Eq.~(12)} of the main text. It corrects a tempting but invalid conclusion, because matching the prior to the aggregated posterior does not generally make $\KL{q_\phi(z\mid o,A)}{p_\eta(z\mid o)}$ vanish for each demonstrated action. Its minimum expected value is the conditional mutual information in \Eq{eq:irreducible_kl}.

\subsection{Gaussian Projection and Network Capacity}

Let $\mathcal G$ denote all observation-measurable Gaussian conditionals. For Gaussian posteriors, define
\begin{align}
\bar\mu(o)&=\Edist{\pdata(A\mid o)}{\mu_q(o,A)},\\
\bar\Sigma(o)&=
\Edist{\pdata(A\mid o)}{\Sigma_q(o,A)}
+\operatorname{Cov}_{\pdata(A\mid o)}\!\left[\mu_q(o,A)\right],
\end{align}
and $\hat\pi(z\mid o)=\Norm{\bar\mu(o)}{\bar\Sigma(o)}$.

\begin{corollary}[Gaussian projection]
\label{cor:gaussian_projection}
The minimizer of $R(\pi)$ over $\mathcal G$ is $\hat\pi$. For $p_0(z)=\Norm{\bm 0}{I}$,
\begin{equation}
R(p_0)-R(\hat\pi)
=\Edist{\pdata(o)}
{\KL{\hat\pi(z\mid o)}{p_0(z)}} .
\label{eq:ideal_gain}
\end{equation}
\end{corollary}

\begin{proof}
Forward-KL projection onto a Gaussian matches the first two moments. The stated covariance is the law of total covariance for the mixture in \Eq{eq:aggpost}. For fixed $o$, abbreviate $q_A=q_\phi(\cdot\mid o,A)$ and $\hat\pi_o=\hat\pi(\cdot\mid o)$. The Gaussian Pythagorean identity gives
\[
\begin{aligned}
\Edist{\pdata(A\mid o)}{\KL{q_A}{p_0}}
={}&\Edist{\pdata(A\mid o)}{\KL{q_A}{\hat\pi_o}}\\
&+\KL{\hat\pi_o}{p_0}.
\end{aligned}
\]
Taking the expectation over $o$ proves \Eq{eq:ideal_gain}.
\end{proof}

\begin{proposition}[Prior-family containment and the network-capacity correction]
\label{prop:containment}
Suppose $\mathcal P_\Theta$ contains the constant map $o\mapsto\Norm{\bm 0}{I}$. Then
\[
R_{\mathcal G}\le R_{\mathcal P_\Theta}\le R_{\mathrm{fix}} ,
\]
which is \hyperref[eq:family_order]{Eq.~(13)} of the main text. Writing
$\epsilon_{\mathrm{approx}}=R_{\mathcal P_\Theta}-R_{\mathcal G}\ge0$ for the approximation error
of the network family,
\begin{equation}
R_{\mathrm{fix}}-R_{\mathcal P_\Theta}
=
\Edist{\pdata(o)}
{\KL{\hat\pi(z\mid o)}{p_0(z)}}
-\epsilon_{\mathrm{approx}} .
\label{eq:network_gain}
\end{equation}
\end{proposition}

\begin{proof}
Both inequalities compare minima over nested sets. Since $\mathcal P_\Theta\subseteq\mathcal G$,
minimizing $R$ over the larger set cannot give a larger value, so
$R_{\mathcal G}\le R_{\mathcal P_\Theta}$. Since $p_0\in\mathcal P_\Theta$ by assumption,
$R_{\mathcal P_\Theta}\le R(p_0)=R_{\mathrm{fix}}$. For \Eq{eq:network_gain}, Corollary
\ref{cor:gaussian_projection} gives $R_{\mathcal G}=R(\hat\pi)$ and
$R_{\mathrm{fix}}-R_{\mathcal G}=\Edist{\pdata(o)}{\KL{\hat\pi(z\mid o)}{p_0(z)}}$. Substituting
$R_{\mathcal P_\Theta}=R_{\mathcal G}+\epsilon_{\mathrm{approx}}$ into
$R_{\mathrm{fix}}-R_{\mathcal P_\Theta}$ gives the claim.
\end{proof}

Containment therefore guarantees a no-larger best attainable regularizer, whereas a strict gain additionally requires enough network capacity that $\epsilon_{\mathrm{approx}}$ stays below the projection term. Neither statement guarantees a training or closed-loop gain after the posterior and the decoder are also retrained.

\subsection{Decoder Risk Under Stochastic Prior Inference}

Let $\ell(A,o,z)$ be the reconstruction loss and define the joint risks
\begin{align}
L_q&=\Edist{\pdata(o,A)}
{\Edist{q_\phi(z\mid o,A)}{\ell(A,o,z)}},\\
L_\pi&=\Edist{\pdata(o,A)}
{\Edist{\pi(z\mid o)}{\ell(A,o,z)}}.
\end{align}
For compactness, write \[ D_\pi(o,A)=\KL{q_\phi(z\mid o,A)}{\pi(z\mid o)}. \]

\begin{proposition}[Expected decoder-risk bound]
\label{prop:gap}
Assume $|\ell(A,o,z)|\le M(o,A)$ for all $z$. For stochastic inference from $\pi(z\mid o)$,
\begin{equation}
|L_\pi-L_q|
\le
\Edist{\pdata(o,A)}
{M(o,A)\sqrt{2D_\pi(o,A)}}.
\label{eq:pinsker}
\end{equation}
If $M(o,A)\le M$, then
\begin{equation}
|L_\pi-L_q|\le M\sqrt{2R(\pi)}.
\label{eq:pinsker_jensen}
\end{equation}
\end{proposition}

\begin{proof}
For each $(o,A)$, the loss has range at most $2M(o,A)$, so its expectation under two latent distributions differs by at most $2M(o,A)$ times their total-variation distance. Pinsker's inequality bounds total variation by $\sqrt{\KL{q_\phi}{\pi}/2}$, yielding \Eq{eq:pinsker}. Under a uniform bound, Jensen's inequality and the definition of $R(\pi)$ give \Eq{eq:pinsker_jensen}.
\end{proof}

The bounded-loss condition is an explicit auxiliary assumption, not a property guaranteed by an unconstrained Gaussian or Laplace likelihood on an unbounded output domain. The proposition applies directly when normalized actions and decoder outputs are restricted to a compact range. More importantly, even the unrestricted optimum $\pi=\bar q_\phi$ gives $R(\pi)=I_r(A;Z\mid O)$, which is generally positive. The adaptive prior can reduce the prior-approximation component of this upper bound; it cannot eliminate the action-specific component without posterior contraction.

Define $V_\pi(o)=\Edist{z\sim\pi(z\mid o)} {\lVert z-\mu_\pi(o)\rVert_2}$.

\begin{corollary}[Prior-mean decoding]
\label{cor:mean_decoding}
Let $\mu_\pi(o)$ be the mean of $\pi(z\mid o)$ and suppose $\ell(A,o,z)$ is uniformly $L$-Lipschitz in $z$. Under the uniform bound of Proposition~\ref{prop:gap},
\begin{equation}
|L_\mu-L_q|
\le M\sqrt{2R(\pi)}
+L\,\Edist{\pdata(o)}{V_\pi(o)} .
\label{eq:mean_bound}
\end{equation}
For a Gaussian prior, the second term is at most $L\,\Edist{\pdata(o)}{\sqrt{\operatorname{tr}\Sigma_\pi(o)}}$.
\end{corollary}

\begin{proof}
Insert the stochastic-prior risk $L_\pi$, use Proposition~\ref{prop:gap} for $|L_\pi-L_q|$, and use Lipschitz continuity for $|L_\mu-L_\pi|$. Jensen's inequality gives the Gaussian second-moment bound.
\end{proof}

The controlled stochastic-prior comparisons use prior sampling, so Proposition~\ref{prop:gap} is the relevant auxiliary result there. Corollary~\ref{cor:mean_decoding} shows why a deterministic-mean deployment requires an additional variance-dependent term and cannot be represented by replacing the inference distribution with a point mass inside the same KL bound.

\subsection{Reparameterization and Expressivity}
\label{app:reparam}

For a Gaussian prior $p_\eta(z\mid o)=\Norm{\mu_p(o)}{\operatorname{diag}\sigma_p^2(o)}$ one can write $z=\mu_p(o)+\sigma_p(o)\odot\epsilon$ with $\epsilon\sim\Norm{\bm 0}{I}$ and define $\widetilde{\mathrm{dec}}(o,\epsilon)=\mathrm{dec}_\theta(o,\mu_p(o)+\sigma_p(o)\odot\epsilon)$. Because the decoder already receives $o$, the fixed-prior model with decoder $\widetilde{\mathrm{dec}}$ represents exactly the action distribution of the adaptive-prior model. A fixed prior therefore imposes no limit on the representable conditional action distribution when the decoder family is closed under this transformation. The two models differ in parameterization: the adaptive prior makes the observation-dependent shift and scale an explicit network output that is regularized by the KL term, which can change optimization and the learned latent organization under a finite architecture and budget. Proposition~1 of the main text concerns the KL term with the posterior and decoder fixed and does not distinguish these effects; the matched experiments measure their net result.

\subsection{What the Latent Visualization Does and Does Not Show}

The beta-CVAE objective admits both informative and collapsed solutions. It does not force task separation, cross-task overlap, or reuse of shared primitives. Conditioning the prior on $o$ only makes observation-dependent Gaussian parameters available to the optimizer. Accordingly, Fig.~\ref{fig:problem_definition_clean} is a qualitative diagnostic of the learned posterior means, not a consequence guaranteed by Proposition~1 of the main text. The panels of \hyperref[fig:latent-regimes]{Fig.~1} of the main text are embedded separately, so the apparent compactness of one panel cannot be compared quantitatively with another, and overlap between task colors does not imply action-mode collapse when the decoder also receives task-relevant observations.

\section{Controlled Action-Head Study and Latent Diagnostics}
\label{app:a2a}

\subsection{Per-Task LIBERO-Spatial Results}
\label{app:spatial-pertask}

\begin{table*}[t]
\centering
\small
\begin{tabular*}{\textwidth}{@{\extracolsep{\fill}}l@{\hspace{9pt}}c@{\hspace{9pt}}c@{\hspace{9pt}}c@{\hspace{9pt}}c@{\hspace{9pt}}c@{\hspace{9pt}}c@{\hspace{9pt}}c@{\hspace{9pt}}c@{\hspace{9pt}}c@{\hspace{9pt}}c@{\hspace{9pt}}c@{\hspace{9pt}}c@{}}
\toprule
& \multirow{2}{*}{\makecell{Val.\ $L_1$\\($\downarrow$)}} & \multicolumn{10}{c}{Per-task success rate (\%)} & \multirow{2}{*}{\makecell{Overall\\SR (\%)}} \\
\cmidrule(lr){3-12}
Action head & & T0 & T1 & T2 & T3 & T4 & T5 & T6 & T7 & T8 & T9 & \\
\midrule
\multicolumn{13}{l}{\emph{CVAE prior variants}}\\
CVAE (per-task prior) & 0.1496 & 84 & 88 & 90 & 86 & 88 & 84 & 90 & \textbf{46} & 82 & 48 & 78.6 \\
\modelname{}~(fixed prior) & 0.1262 & 94 & 94 & 92 & 90 & 94 & 90 & 92 & 42 & 84 & \textbf{52} & 82.4 \\
\modelname{} (adaptive prior) & \textbf{0.1184} & \textbf{100} & \textbf{96} & \textbf{96} & \textbf{98} & \textbf{98} & \textbf{92} & \textbf{98} & 42 & \textbf{96} & \textbf{52} & \textbf{86.8} \\
\midrule
\multicolumn{13}{l}{\emph{Alternative continuous action heads}}\\
Diffusion & 0.5301 & \textbf{62} & 44 & 62 & 64 & 34 & 26 & 48 & 44 & 54 & 32 & 47.0 \\
Flow matching & \textbf{0.4808} & 48 & \textbf{58} & 54 & 72 & \textbf{50} & 38 & \textbf{72} & \textbf{54} & \textbf{56} & \textbf{38} & \textbf{54.0} \\
Normalizing flow & 0.5243 & 52 & 46 & \textbf{72} & \textbf{76} & 30 & \textbf{44} & 60 & 50 & 42 & 22 & 49.4 \\
\bottomrule
\end{tabular*}
\caption{\textbf{Controlled LIBERO-Spatial action-head comparison.} Per-task success is in percent. All six heads share the frozen Qwen3-VL-2B backbone, data split, optimizer, schedule, and 40k-step budget. Overall SR aggregates 500 rollouts. Bold marks the best value within each block.}
\label{tab:action_heads}
\end{table*}

Tab.~\ref{tab:action_heads} expands \hyperref[tab:action-heads]{Tab.~3} of the main text. Tasks T0--T9 follow the canonical LIBERO-Spatial task order used by the benchmark. Diffusion and flow matching use 20 and 10 generation steps, and the normalizing flow and all CVAE variants generate a chunk in a single pass. Under the fixed 40k-step budget, \modelname{} attains the highest overall success. Without multi-seed success-versus-step curves, this comparison does not establish a general convergence-rate ordering.

\subsection{Action-Head Architectures}
\label{app:head-arch}

All six heads of \hyperref[tab:action-heads]{Tab.~3} of the main text read the same frozen Qwen3-VL-2B representation and DINOv2-S visual features, keep a trunk of hidden width 512, and predict a chunk of $H=8$ actions in $\mathbb R^{7}$ under the identical 40k-update schedule of Tab.~\ref{tab:sft_hparams}. They differ only in how that chunk is produced from the trunk.

\begin{table}[h]
\centering
\footnotesize
\begin{tabular*}{\columnwidth}{@{\extracolsep{\fill}}l@{\hspace{4pt}}c@{\hspace{4pt}}c@{\hspace{4pt}}c@{}}
\toprule
Action head & Sampled from & Passes & Params \\
\midrule
\multicolumn{4}{l}{\emph{CVAE variants: one decoder pass, latent $z\in\mathbb R^{32}$}}\\
Per-task prior & $\Norm{\mu_c}{\sigma_c^2}$ & 1 & 103.80M \\
Fixed prior $p_0$ & $\Norm{\bm 0}{I}$ & 1 & 103.80M \\
Adaptive prior & $\Norm{\mu_p(o)}{\Sigma_p(o)}$ & 1 & 104.40M \\
\midrule
\multicolumn{4}{l}{\emph{Alternatives: no latent bottleneck, directly in $\mathbb R^{H d_a}$}}\\
Diffusion (DDPM) & $\Norm{\bm 0}{I}$ & 20 & 11.06M \\
Flow matching & $\Norm{\bm 0}{I}$ & 10 & 11.03M \\
Normalizing flow & $\Norm{\bm 0}{I}$ & 1 & 29.93M \\
\bottomrule
\end{tabular*}
\caption{\textbf{What differs between the six action heads.} Passes counts sequential generation passes per chunk. Params counts trainable parameters, excluding the frozen Qwen3-VL-2B and DINOv2-S.}
\label{tab:head-arch}
\end{table}

The three CVAE rows share the posterior, decoder, and latent dimension of \hyperref[sec:method:cvae]{Sec.~3.2} of the main text and differ only in the distribution the latent is drawn from at deployment, so a single decoder pass produces the whole chunk. The per-task prior is a learned diagonal Gaussian per task, and the adaptive prior is a network on the VLM hidden state and joint state that outputs the mean and log-variance of the 32-dimensional latent. During training and validation the latent is drawn from the posterior, which encodes the target chunk. At evaluation it is drawn once from the respective prior. The three alternative heads carry no latent bottleneck and generate the $H d_a=56$ action dimensions directly from Gaussian noise. Diffusion is sampled with 20 reverse steps, flow matching integrates its velocity field with 10 Euler steps, and the normalizing flow generates a chunk with one inverse pass.

\subsection{Inference Latency}
\label{app:latency}

\begin{table}[h]
\centering
\footnotesize
\begin{tabular*}{\columnwidth}{@{\extracolsep{\fill}}l@{\hspace{3pt}}c@{\hspace{3pt}}c@{\hspace{3pt}}c@{}}
\toprule
Action head & Head & + DINOv2 & Full policy \\
\midrule
Diffusion (20) & 31.17 / 31.69 & 40.94 / 42.20 & 78.85 / 80.09 \\
Flow matching (10) & 10.21 / 10.42 & 19.49 / 23.22 & 57.89 / 58.39 \\
Norm.\ flow & 3.40 / 3.48 & 12.36 / 12.57 & 51.60 / 52.36 \\
CVAE, per-task & 7.95 / 8.08 & 17.12 / 17.29 & 55.92 / 58.04 \\
CVAE, fixed & 7.84 / 8.03 & 16.99 / 17.20 & 54.79 / 55.61 \\
CVAE, adaptive & 7.95 / 8.07 & 17.34 / 17.77 & 55.82 / 62.43 \\
\bottomrule
\end{tabular*}
\caption{\textbf{Inference latency (ms, median / 95th percentile)} of the final LIBERO-Spatial checkpoints, 400 timed calls per head and scope.}
\label{tab:latency}
\end{table}

All six heads were timed on the same GPU with batch size 1 and $H=8$, in BF16 except the normalizing-flow inverse, which runs in FP32. Each head was warmed up and then timed on the same eight fixed observations in two opposite head orders. \emph{Head} times the action head alone, \emph{+ DINOv2} adds image-feature extraction, and \emph{Full policy} adds image preprocessing and the Qwen3-VL-2B forward pass; camera capture, model loading, and simulator or robot execution are excluded. The adaptive prior adds 608{,}576 parameters to the fixed-prior head. The timings are repeated calls of one model per head on one machine and describe these checkpoints rather than providing a latency guarantee.

\subsection{Latent-Space Visualization}
\label{app:three_regimes}

\begin{figure*}[t]
\centering
\includegraphics[width=1.0\textwidth]{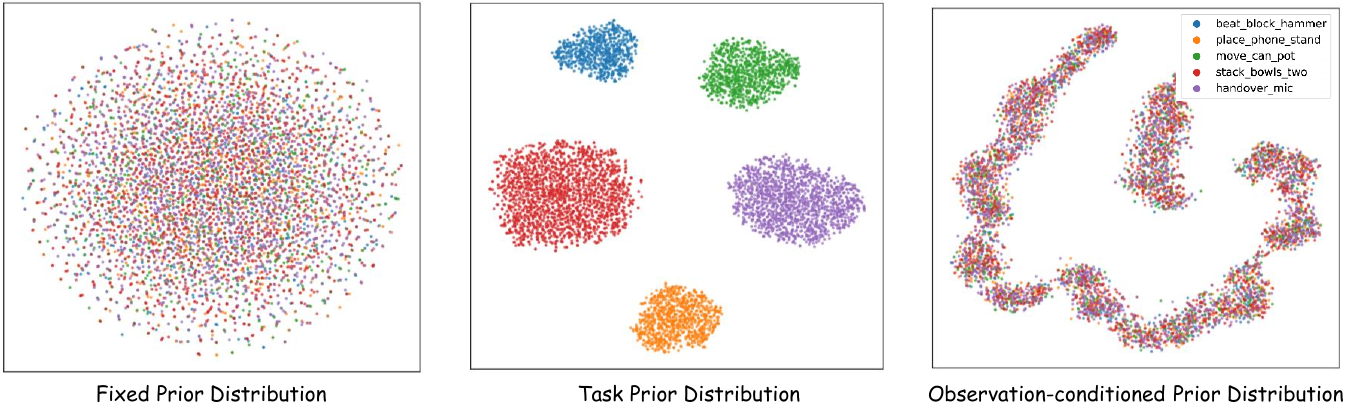}
\caption{\textbf{t-SNE of validation posterior means for three prior choices on five RoboTwin2.0 tasks.} Colors denote task identity. The embedding uses perplexity 30 and random seed 0; it is qualitative and does not establish reuse of shared manipulation primitives.}
\label{fig:problem_definition_clean}
\end{figure*}

Fig.~\ref{fig:problem_definition_clean} embeds the 32-dimensional posterior means $\mu_q(o,A)$ saved by each SFT run. The fixed-prior representation has substantial cross-task overlap, the per-task prior forms more separated task-associated regions, and the adaptive prior shows both organization and overlap. These patterns are consistent with the prior changing latent organization, but t-SNE distances do not measure action similarity or causal reuse of low-level skills.

\subsection{RoboTwin2.0 Validation Curves}

\begin{figure*}[t]
\centering
\includegraphics[width=1.0\textwidth]{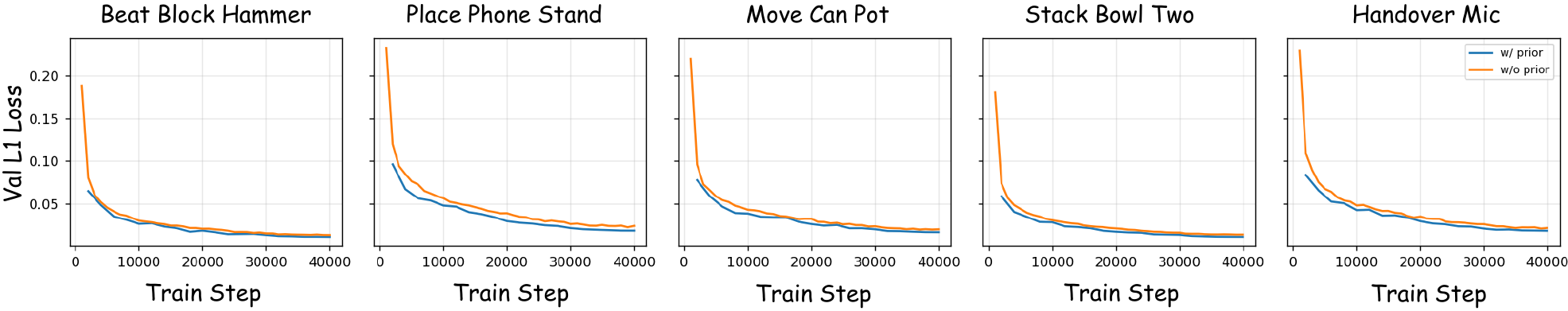}
\caption{\textbf{Validation $L_1$ for matched fixed- and adaptive-prior CVAE heads.} Both variants use a frozen Qwen3-VL-2B backbone and the same joint 40k-step RoboTwin2.0 schedule. Curves are shown for the five available tasks.}
\label{fig:valcurve}
\end{figure*}

The adaptive-prior run has lower validation $L_1$ on the five plotted tasks throughout the recorded checkpoints. PPS has the largest average reduction, about 19\%. These curves come from one training seed and do not include uncertainty bands; they are reconstruction diagnostics rather than direct measurements of \hyperref[eq:aggregation]{Eq.~(12)} of the main text. Like all validation $L_1$ values in this paper, they are computed with the latent drawn from the posterior, which sees the target chunk, and therefore measure reconstruction rather than deployment prediction error.

\section{Hyperparameters and Refinement Details}
\label{app:hparams}

This appendix collects the hyperparameters of both training stages. Tab.~\ref{tab:sft_hparams_full} covers the full InternVL2-8B pipeline behind every result outside the smaller Qwen3-VL-2B studies, Tab.~\ref{tab:sft_hparams} covers the Qwen3-VL-2B pipeline of the controlled action-head comparison, and Tab.~\ref{tab:rft_hparams} covers chunk-residual RFT. Within each table the fixed- and adaptive-prior variants share every entry, so the prior is the only difference between them.

\subsection{Full-Pipeline SFT Configuration}

Tab.~\ref{tab:sft_hparams_full} lists the SFT settings of the full InternVL2-8B pipeline on LIBERO and RoboTwin2.0.

\begin{table}[h]
\centering
\footnotesize
\begin{tabular*}{\columnwidth}{@{\extracolsep{\fill}}l@{\hspace{4pt}}c@{\hspace{4pt}}c@{}}
\toprule
Setting & LIBERO & RoboTwin2.0 \\
\midrule
VLM backbone & \multicolumn{2}{c}{InternVL2-8B~\citep{chen2024internvl}} \\
VLM adaptation & \multicolumn{2}{c}{full fine-tuning} \\
Trainable modules & \multicolumn{2}{c}{CVAE action head and prior} \\
Action dimension & 7 & 14 \\
Demonstrations & filtered official & 1{,}000 per task \\
Evaluation & 500 / suite & 100 seeds / task \\
Inference & \multicolumn{2}{c}{one prior sample per chunk} \\
Hardware & \multicolumn{2}{c}{$8\times$ A800 80\,GB} \\
\bottomrule
\end{tabular*}
\caption{\textbf{Full-pipeline SFT configuration.} The fixed- and adaptive-prior variants share
every setting listed here, so the prior is the only difference between them.}
\label{tab:sft_hparams_full}
\end{table}

\subsection{Controlled SFT Configuration}

Tab.~\ref{tab:sft_hparams} lists the settings of the controlled action-head comparison in \hyperref[tab:action-heads]{Tab.~3} of the main text, which uses the smaller frozen Qwen3-VL-2B backbone.

\begin{table}[h]
\centering
\footnotesize
\begin{tabular}{@{\hspace{3pt}}l@{\hspace{6pt}}l@{\hspace{3pt}}}
\toprule
Setting & Value \\
\midrule
VLM / image encoder & Qwen3-VL-2B / DINOv2-S \\
Trainable modules & CVAE action head and prior \\
Latent dimension & 32 \\
Chunk length / action dim. & 8 / 7 \\
Action-head hidden dimension & 512 \\
Optimizer & AdamW, $\mathrm{lr}=10^{-4}$ \\
Weight decay / betas & $10^{-4}$ / $(0.9,0.95)$ \\
Schedule & cosine, 200-step warmup \\
Training budget & 40k updates \\
Validation split & 5\% \\
Evaluation & 50 episodes $\times$ 10 tasks \\
Inference & one prior sample per chunk \\
\bottomrule
\end{tabular}
\caption{\textbf{Controlled LIBERO-Spatial SFT configuration.} All six heads of \hyperref[tab:action-heads]{Tab.~3} of the main text share these settings where applicable.}
\label{tab:sft_hparams}
\end{table}

\subsection{Chunk-Residual RFT Configuration}

The implementation uses three rollout actors and a five-rank distributed data-parallel (DDP) learner on one eight-GPU node. Each replay item stores the chunk-start observation, the composed behavior chunk, per-step rewards, cumulative terminal flags, and the next observation. Because the stochastic CVAE latent is internal policy noise rather than critic state, the learner draws a fresh base chunk when evaluating the current policy, while the replayed behavior action remains the critic target action.

The residual actor is trained on the chunk-level SAC objective together with a behavior anchor. Write $A_k=A_k^{\mathrm{base}}+\Delta A_k$ for the chunk the current policy composes at $o_t$ and $A_k^{\mathrm{beh}}$ for the chunk that was actually executed and stored in replay. Over a sampled batch $\mathcal B$ the actor loss is
\begin{equation}
\begin{split}
\mathcal L_{\pi}(\omega)={}&\mathbb{E}_{\mathcal B}\big[\alpha\log\pi_\omega^\Delta(\Delta A_k\mid o_t,A_k^{\mathrm{base}})\\
&\qquad-\min_{i}Q_{\xi_i}(o_t,A_k)\big]\\
&+\lambda_{\mathrm{BC}}\,\Edist{\mathcal B}{\big\lVert A_k-A_k^{\mathrm{beh}}\big\rVert_2^2} ,
\end{split}
\label{eq:actor_loss}
\end{equation}
with the squared error averaged over the $Hd_a$ chunk entries, which is the convention the reported $\lambda_{\mathrm{BC}}$ values assume. The coefficient is held at $0.5$ for the first 2k updates and then annealed on a cosine schedule over the next 20k to a floor of $0.05$, as listed in Tab.~\ref{tab:rft_hparams}. The anchor holds the composed chunk near the data while the warm-started critics are still inaccurate away from the demonstration distribution, and its decay releases that constraint once online data has corrected them.

\paragraph{Which entropy is regularized.} Let $B=A_k^{\mathrm{base}}$ denote the base chunk sampled from the frozen SFT policy at $o$, with law $b(\cdot\mid o)$, and $\Delta=\Delta A_k$. The log-density of \hyperref[eq:residual_density]{Eq.~(15)} of the main text, used in the actor loss and in the critic target of \hyperref[eq:chunk_critic_target]{Eq.~(19)}, is conditioned on the sampled $B$, so the regularized quantity is the conditional residual entropy $\mathbb E_{B\sim b(\cdot\mid o)}[\mathcal H(\Delta\mid o,B)]$. The composed chunk $A=B+\Delta$ has the mixture density $\rho(a\mid o)=\int\pi_\omega^\Delta(a-B\mid o,B)\,b(dB\mid o)$. Since adding $B$ is a translation for fixed $(o,B)$, $\mathcal H(A\mid O,B)=\mathcal H(\Delta\mid O,B)$ and hence $\mathcal H(A\mid O)=\mathcal H(\Delta\mid O,B)+I(A;B\mid O)$ whenever these entropies are finite. Freezing the base policy does not make the mutual-information term vanish or stay constant as the residual changes, so the objective is not the marginal entropy of the composed policy.

\paragraph{Critic warm start.} Before online interaction, the critics are warm-started with Cal-QL~\citep{nakamoto2023cal} for $N_{\mathrm{off}}$ updates on chunk transitions built from the demonstrations, as in \hyperref[alg:adaptm-training]{Alg.~1} of the main text.

\paragraph{Chunk-level return.} The chunk reward sums the $H$ primitive rewards up to the first termination without within-chunk discounting, and bootstrapping uses $\Gamma=\gamma^H$ between chunks. This is the chunk-level objective of \hyperref[eq:chunk_return]{Eq.~(18)} of the main text. Matching the primitive-step discounted return exactly would require weighting the $j$-th reward of a chunk by $\gamma^j$.

\begin{table}[h]
\centering
\scriptsize
\begin{tabular}{@{\hspace{2.5pt}}l@{\hspace{5pt}}l@{\hspace{5pt}}l@{\hspace{2.5pt}}}
\toprule
Setting & LIBERO & RoboTwin2.0 \\
\midrule
Chunk length $H$ & 8 & 10 \\
Action dimension & 7 & 14 \\
Residual scale $s_\Delta$ & 0.1 & 0.5 \\
Actor / critic width & 256 / 256 & 256 / 256 \\
Actor / critic layers & 3 / 3 & 3 / 3 \\
Actor learning rate & $2{\times}10^{-4}$ & $2{\times}10^{-4}$ \\
Critic learning rate & $4{\times}10^{-4}$ & $4{\times}10^{-4}$ \\
Primitive discount $\gamma$ & 0.99 & 0.99 \\
Target update $\tau$ & 0.005 & 0.005 \\
Entropy coefficient $\alpha$ & 0.01 (fixed) & 0.01 (fixed) \\
BC weight & $0.5\rightarrow0.05$ & $0.5\rightarrow0.05$ \\
BC hold / cosine decay & 2k / 20k & 2k / 20k \\
Batch size per learner rank & 8 & 8 \\
Maximum learner updates & 200k & 200k \\
\bottomrule
\end{tabular}
\caption{\textbf{Chunk-residual SAC hyperparameters.} The residual itself is tanh-bounded before being added to the frozen base chunk.}
\label{tab:rft_hparams}
\end{table}

\section{Execution-Efficiency Diagnostic}
\label{app:rft-improvement-analysis}

\begin{figure*}[t]
\centering
\includegraphics[width=1.0\textwidth]{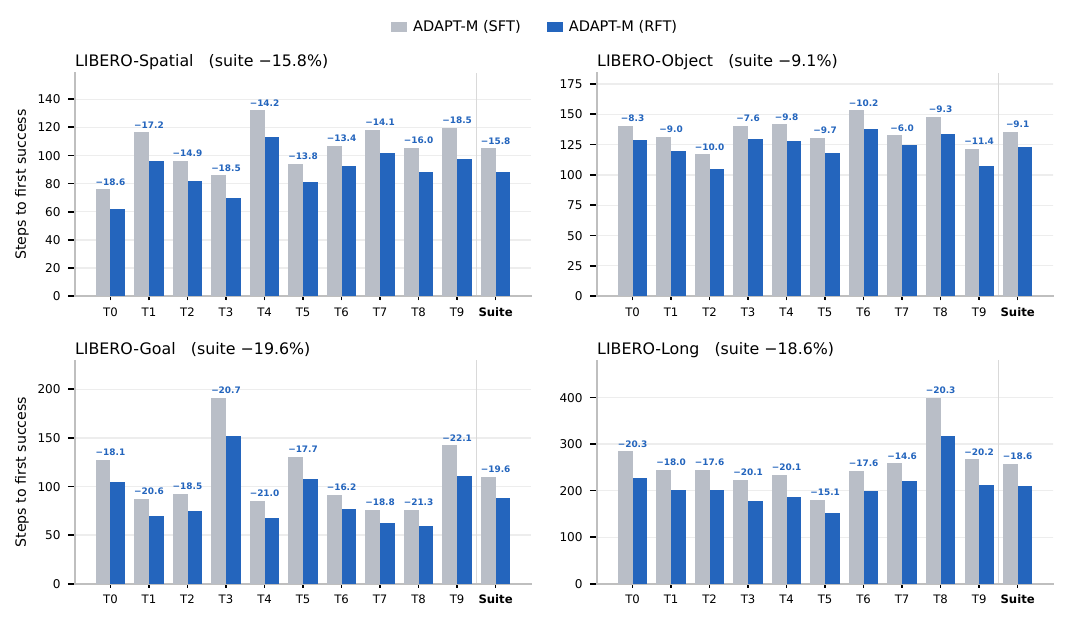}
\caption{\textbf{Per-task steps to first success before and after residual RFT.} Each pair is one LIBERO task, and the rightmost pair in each panel pools that suite's ten tasks. Percentages are the relative reduction. Panels use independent $y$ axes, since the Long tasks are about 2.5 times as long as the others. Lower is better.}
\label{fig:rft-efficiency-pertask}
\end{figure*}

Fig.~\ref{fig:rft-efficiency-pertask} reports the success-conditioned mean steps to first success for every LIBERO task before and after residual RFT, with the pooled suite means reported in the main text shown alongside them. Each mean is taken over the episodes that the respective policy solves (its own successful episodes), not over the episodes that both policies solve. Because failed episodes are excluded, this diagnostic can change both when successful trajectories become shorter and when the set of successful rollouts changes. We therefore report it alongside success rate and do not interpret it as an all-rollout latency measure.

Every task shortens. The per-task reductions span 13.4\% to 18.6\% on Spatial, 6.0\% to 11.4\% on Object, 16.2\% to 22.1\% on Goal, and 14.6\% to 20.3\% on Long. Each of those bands is about five to six points wide, against a 10.5-point range separating the four suite means, so which suite a task belongs to predicts its reduction better than its position within that suite does. Object has both the lowest mean and the smallest reductions overall. Absolute cost varies far more than the relative gain, since the Long tasks start between 180 and 400 steps while several Spatial and Goal tasks start below 100. The caveat above applies at task level as well, since a task whose set of successful rollouts changes under RFT contributes a reduction that shorter trajectories alone do not explain.

\section{Real-Robot Deployment}
\label{app:real}

The physical platform pairs two AgileX PiPER arms with three RealSense D435 cameras, one head camera and two wrist cameras, arranged to match the simulated RoboTwin2.0 tabletop. All real-robot policies use the InternVL2-8B pipeline of the main text. We describe the interface of the deployment code used for these policies. The policy outputs absolute 14-dimensional targets, six joint angles in radians and one gripper opening in $[0,1]$ per arm, which the driver converts to the arm's native units (0.001$^\circ$ per joint unit; the gripper opening scaled to a maximum of 70{,}000 units). Each camera is captured at $640\times480$ and 30\,fps, resized to $320\times240$ with area interpolation, JPEG-encoded at quality 85, and sent to the policy server in the order head, left, right; the server converts the images to RGB and applies the InternVL preprocessing (tiles of $448\times448$, at most three per image). The deployment wrapper sends only the first action of each predicted chunk to the arms and then queries the policy again. Before each trial both arms move to a fixed initial joint configuration at reduced speed and settle for 2\,s.

\begin{table}[h]
\centering
\footnotesize
\begin{tabular*}{\columnwidth}{@{\extracolsep{\fill}}c@{\hspace{3pt}}c@{\hspace{3pt}}c@{\hspace{3pt}}c@{}}
\toprule
Successes & Interval (\%) & Successes & Interval (\%) \\
\midrule
0/10 & [0.0, 27.8] & 6/10 & [31.3, 83.2] \\
1/10 & [1.8, 40.4] & 7/10 & [39.7, 89.2] \\
2/10 & [5.7, 51.0] & 8/10 & [49.0, 94.3] \\
3/10 & [10.8, 60.3] & 9/10 & [59.6, 98.2] \\
4/10 & [16.8, 68.7] & 10/10 & [72.2, 100.0] \\
5/10 & [23.7, 76.3] & & \\
\bottomrule
\end{tabular*}
\caption{\textbf{95\% Wilson intervals for ten real-robot trials}, applicable to every per-task entry of \hyperref[tab:sim2real]{Tab.~5} of the main text.}
\label{tab:wilson10}
\end{table}

With ten trials per task, a per-task interval spans 28 to 53 points (Tab.~\ref{tab:wilson10}), so the per-task differences in \hyperref[tab:sim2real]{Tab.~5} of the main text are not individually distinguishable from evaluation noise. Pooled over the six tasks, the fixed-prior SFT, adaptive-prior SFT, and adaptive-prior RFT policies reach 21/60 [24.2, 47.6], 26/60 [31.6, 55.9], and 37/60 [49.0, 72.9].

\end{document}